\documentclass[11pt]{article}

\usepackage[final]{acl}

\usepackage{times}
\usepackage{latexsym}
\usepackage[T1]{fontenc}
\usepackage[utf8]{inputenc}
\usepackage{microtype}
\usepackage{inconsolata}
\usepackage{graphicx}

\usepackage{amsmath}
\usepackage{booktabs}
\newcommand{\name}{FT-GRPO}

\title{Break the Loop with Good Attention:\\
Visual-Attention-Based Probes in GRPO Rewards to Mitigate Repetition Collapse}

\author{
  Isabella Beltran Shapland\textsuperscript{1},
  Hardy Chen\textsuperscript{1},
  Cihang Xie\textsuperscript{1},
  Yuyin Zhou\textsuperscript{1} \\
  \textsuperscript{1}University of California, Santa Cruz \\
  \texttt{isabshapland@gmail.com},
  \texttt{hchen403@ucsc.edu},
  \texttt{cixie@ucsc.edu},
  \texttt{yzhou284@ucsc.edu}
}

\begin{document}
\maketitle

\begin{abstract}
Reasoning vision--language models trained with GRPO can fail on hard or out-of-distribution inputs by repeating until they exhaust the generation budget instead of answering. We find this collapse coincides with attention drifting from the image to generated text, and that layer--head attention predicts response correctness. Because this signal is imperfect, direct reward shaping can favor confident misreads. We introduce \textbf{\name}, which uses a frozen attention probe only within task-reward ties through an order-preserving advantage perturbation. Non-tied rollouts remain vanilla-equivalent, and the probe requires no new grounding annotations. On Qwen3-VL-8B-Thinking, \name{} improves in-domain accuracy by $3.4$ points and the seven-benchmark OOD mean by $2.4$ points, while reducing 4-gram repetition and truncation by roughly one third. A length control costs $20.9$ in-domain points, and random or repetition controls do not reproduce the joint gain.
\footnote{Code and resources: \url{https://github.com/isabee426/break-the-loop}}
\end{abstract}


\section{Introduction}

Group Relative Policy Optimization (GRPO)~\citep{shao2024deepseekmathpushinglimitsmathematical} post-trains reasoning models without a separate value model. On difficult or out-of-distribution vision--language inputs, however, models can repeat their reasoning until they exhaust the generation budget instead of answering~\citep{pipis2025waitwaitwaitreasoning,xu2022breaktheloop}. We refer to this as \emph{repetition collapse}. It coincides with attention drifting from the image toward generated text~\citep{huang2026persistentvisualmemorysustaining,chu2025qwenlookagainguiding}. Length and repetition penalties risk suppressing useful reasoning; adaptive variants add gates and thresholds but still target surface behavior~\citep{liu2025learnreasonefficientlyadaptive,yu2025dapoopensourcellmreinforcement}. Visual attention is an informative but fallible signal, so we need a way to use it without letting its errors override correctness.

We test layer--head visual attention using eight rollouts for each of $6{,}000$ VLAA-Thinking samples~\citep{chen2025sftrlearlyinvestigation}. A logistic probe predicts content correctness with $0.796$ held-out AUROC, while $95.4\%$ of response groups contain a task-reward tie and $34.4\%$ are fully tied, yielding no vanilla-GRPO gradient for those prompts. Probe scores also correlate negatively with repetition and truncation.  The probe measures an empirically correctness-associated attention signal rather than serving as a correctness oracle or a validated measure of visual grounding; a visually attentive response can still misread the image. This combination motivates using it only where the verifier is indifferent.

We introduce \textbf{\name} (Faith-Tiebreak GRPO), which uses the frozen probe score only within task-reward ties. A bounded, zero-sum perturbation ranks partial ties without crossing reward levels; for fully tied groups, the probe recovers a scaled signal where vanilla GRPO provides none. Task correctness remains the primary ordering.

On Qwen3-VL-8B-Thinking, \name{} improves held-out in-domain accuracy from $69.3\%$ to $72.7\%$ and the seven-benchmark OOD mean from $47.5\%$ to $49.9\%$. Gains concentrate on in-domain math ($+8.4$), multiple choice ($+4.4$), and OOD MathVision ($+6.3$). Truncation falls from $18.3\%$ to $12.6\%$ and 4-gram repetition from $15.3\%$ to $10.6\%$. A length tie-break costs $20.9$ in-domain points, while random and repetition controls do not reproduce the joint gain. Together, the controls isolate an empirically correctness-associated attention signal rather than brevity or arbitrary tie perturbation as the useful signal.

\section{Preliminary}

Let $x=(I,q)$ be an image--question prompt and $y=(y_1,\ldots,y_T)$ a response sampled from policy $\pi_\theta$. We denote the visual- and response-token positions by $\mathcal{V}$ and $\mathcal{R}$, and the normalized causal-attention weight from response position $t$ to context token $u$ at layer $\ell$ and head $h$ by $a^{\ell,h}_{t,u}$.

For each prompt, GRPO~\citep{shao2024deepseekmathpushinglimitsmathematical} samples $G$ responses and assigns reward $r_i=s_i+\eta m_i$, where $s_i$ is the task-verifier score, $m_i$ indicates valid answer formatting, and $\eta=0.1$. The verifier is binary for digit, multiple-choice, and math tasks and uses intersection-over-union for localization. Vanilla GRPO standardizes rewards within each group:
\begin{equation}
A_i^{(0)}=\frac{r_i-\bar r}{\sigma_r+\epsilon},
\label{eq:vanilla-advantage}
\end{equation}
where $\bar r$ and $\sigma_r$ are the group mean and unbiased standard deviation. The same advantage is applied to every response token. Tied rewards receive identical advantages; if the whole group is tied, every advantage is zero and the prompt supplies no policy-gradient signal.

\section{Method}

\subsection{Preliminary Experiment: Attention Predicts Correctness}

Before RL training, we ask whether visual attention distinguishes responses that coarse outcome rewards treat alike. Frozen Qwen3-VL-8B-Thinking generates eight responses for each of $6{,}000$ VLAA-Thinking questions spanning counting, multiple choice, mathematics, and localization. We split by question into $4{,}800$ discovery and $1{,}200$ held-out questions.

Following Lookback Lens~\citep{chuang-etal-2024-lookback}, we measure how much each layer and head attends from generated text back to the image:
\begin{equation}
\phi_{\ell,h}(x,y)=\frac{1}{|\mathcal{R}|}
\sum_{t\in\mathcal{R}}\sum_{u\in\mathcal{V}}a^{\ell,h}_{t,u}.
\label{eq:lookback-feature}
\end{equation}
Qwen3-VL-8B has 36 layers and 32 heads, giving $1{,}152$ features per response. Using format-agnostic correctness labels, we compare mean attention, layer averages, and the full layer--head vector with an $\ell_2$-regularized logistic probe
\begin{equation}
f_\psi(x,y)=\sigma\!\left(\mathbf{w}^{\mathsf T}\Phi(x,y)+b\right).
\label{eq:faith-probe}
\end{equation}
Ground truth is used only to construct discovery labels and is never provided to the probe.
We balance correct and incorrect discovery examples within each verifier and cap all verifiers equally, then evaluate on every held-out response.

\begin{table}[t]
\centering
\small
\begin{tabular}{lc}
\toprule
Attention features & AUROC \\
\midrule
Shuffled labels & 0.478 \\
Mean attention & 0.592 \\
Layer averages & 0.674 \\
Layer--head features & \textbf{0.796} \\
\bottomrule
\end{tabular}
\caption{Correctness prediction on held-out responses.}
\label{tab:attention-correctness-auroc}
\end{table}

The full representation reaches $0.796$ held-out AUROC, while label shuffling is near chance and averaging loses substantial signal (Table~\ref{tab:attention-correctness-auroc}). Within the 515 held-out prompts containing both outcomes, the probe ranks a correct response higher in $74.9\%$ of pairs. On vanilla-policy responses, its score correlates negatively with 4-gram repetition ($r=-0.47$) and truncation ($r=-0.28$). The probe remains imperfect, and $95.4\%$ of response groups contain a task-reward tie and $34.4\%$ are fully tied. These findings motivate tie-only use; Appendix~\ref{app:probe-experiment} gives full diagnostics.

\subsection{\name: Tie-Constrained GRPO}

During policy training, each response is re-forwarded through the frozen base VLM; both the base VLM and probe remain fixed. A group is partially tied if it contains a cluster of equal rewards and at least one other reward level, and fully tied if all G rewards are equal. We first compute the vanilla advantages in Eq.~\ref{eq:vanilla-advantage}. Consider a cluster $C$ of $K\geq2$ equal advantages in a group containing another reward level. Let $\Delta_C$ be the distance to the nearest distinct advantage and let $\rho_i\in\{0,\ldots,K-1\}$ be the ascending rank of probe score $f_i$, which we call the Faith score. We set
\begin{equation}
\widetilde A_i=A_i^{(0)}+
\alpha\Delta_C\left(\frac{\rho_i}{K-1}-\frac{1}{2}\right),
\quad i\in C,
\label{eq:tiebreak-jitter}
\end{equation}
with $\alpha=0.5$. The offsets are zero-sum and bounded by $\alpha\Delta_C/2$: non-tied responses remain unchanged, the group mean is preserved, and for $0<\alpha\leq1$ no response can cross a distinct task-reward level. Unavailable scores are excluded; if fewer than two valid scores remain or they are uniform, no perturbation is applied.

\begin{table*}[ht]
\vspace{-20pt}
\centering
\scriptsize
\setlength{\tabcolsep}{2.5pt}
\resizebox{\textwidth}{!}{%
\begin{tabular}{l|cccc|ccc|ccc|cc|c}
\toprule
 & \multicolumn{4}{c|}{VLAA-Heldout} & \multicolumn{3}{c|}{Math} & \multicolumn{3}{c|}{General} & \multicolumn{2}{c|}{Medical} & \\
\cmidrule(lr){2-5}\cmidrule(lr){6-8}\cmidrule(lr){9-11}\cmidrule(lr){12-13}
Method & Digit & MCQ & Math & IoU & MathVista & MathVision & MMMU-Pro & MMStar & BLINK & RealWorldQA & VQA-RAD & SLAKE & Overall \\
\midrule
Zero-shot (no RL) & 94.0 & 84.0 & 43.2 & 24.8 & 32.8 & 19.8 & 40.5 & 66.1 & 50.0 & 54.2 & 51.1 & 50.6 & 50.9 \\
\midrule
\multicolumn{14}{l}{\textit{Baseline}} \\
\midrule
Vanilla GRPO & \textbf{96.8} & 87.2 & 58.8 & 34.4 & 33.7 & 25.4 & 44.3 & 68.5 & 52.9 & 54.4 & 53.0 & \textbf{53.4} & 55.2 \\
Length tie-break & 82.4 & 65.6 & 9.2 & 36.4 & \textbf{35.9} & \textbf{37.7} & \textbf{49.0} & \textbf{70.5} & 52.7 & \textbf{59.7} & \textbf{54.2} & 52.4 & 50.5 \\
Random tie-break & \textbf{96.8} & 89.6 & 60.8 & 34.0 & 35.2 & 25.8 & 44.7 & 67.0 & 53.2 & 55.4 & 53.2 & 52.3 & 55.7 \\
Repetition tie-break & 95.2 & 86.8 & 57.6 & 32.8 & 34.6 & 24.0 & 42.2 & 67.7 & 51.9 & 55.4 & 53.3 & 52.2 & 54.5 \\
\midrule
\textbf{\name{} (Ours)} & 94.4 & \textbf{91.6} & \textbf{67.2} & \textbf{37.6} & 35.5 & 31.7 & 48.3 & 68.6 & \textbf{53.3} & 57.9 & 54.0 & 52.9 & \textbf{57.8} \\
\bottomrule
\end{tabular}%
}
\caption{Held-out accuracy (\%). VLAA is in-domain; other datasets are OOD. Overall averages the 12 columns; best results are bold.}
\label{tab:main_result}
\end{table*}

When the whole group is tied, $A_i^{(0)}=0$ and no neighboring reward level defines $\Delta_C$. We instead use
\begin{equation}
\widetilde A_i=\beta\,
\frac{f_i-\bar f}{\max(\sigma_f,\tau)},
\qquad \tau=0.01,
\label{eq:all-tied-rescue}
\end{equation}
where $\bar f$ and $\sigma_f$ are the within-group probe statistics. The scale $\beta$ is the batch mean of $|A_j^{(0)}|$ over non-tied groups; if the whole batch is tied, $\beta=0$. Thus the rescue is zero-sum and matches the current advantage scale. The ordering guarantee concerns advantages within a sampled group. In all-wrong fully tied groups, Eq. 5 assigns positive advantage to the wrong responses scored highest by the probe. At $S^*=150$ these are 13.7\% of fully tied groups.

For comparison, our additive baseline uses
\begin{equation}
r_i^{\mathrm{add}}=m_i[\lambda s_i+(1-\lambda)f_i]+\eta m_i.
\label{eq:composite-reward}
\end{equation}
where we use $\lambda=0.7$. Unlike \name{}, it can alter the ordering imposed by task correctness, particularly for continuous verifier scores.

\section{Experiment}

\subsection{Experimental Setup}

\paragraph{Training.} We fully fine-tune Qwen3-VL-8B-Thinking~\citep{bai2025qwen3vltechnicalreport} with GRPO in Verl~\citep{Sheng_2025} on a stratified VLAA-Thinking subset~\citep{chen2025sftrlearlyinvestigation} covering four tasks ($4{,}000/400/1{,}000$ train/validation/test). Primary arms train for 250 steps with group size $G=8$ and share data, rewards, and optimization; only the within-tie signal changes. 

No validation or test prompt enters probe fitting or hyperparameter selection. The probe corpus is the 4,000 RL-training prompts plus 2,000 additional math prompts deduplicated by ID and (image, question) against all three RL splits. The probe's 1,200 held-out prompts are held out from probe fitting only: they are drawn from the same 6,000-prompt corpus, which contains the RL training prompts. The RL validation and test prompts never enter probe fitting. No (image, question) pair occurs in more than one RL split. 51 of 1,000 test records share an image with training (6 test images also appear in validation); excluding them gives +3.4 [+1.4, +5.4] on the remaining 949. Details are in Appendix~\ref{app:implementation-details}.

\paragraph{Matched comparisons.} The base model receives no RL, while vanilla GRPO uses only task-verifier and format rewards. Three controls reuse \name{}'s tie machinery: \emph{length} favors fewer tokens, \emph{random} uses seeded uniform scores, and \emph{repetition} favors a lower maximum repeated 8-token n-gram frequency. They isolate brevity, arbitrary perturbation, and direct anti-looping; Appendix~\ref{app:control-tiebreakers} gives exact definitions.

\paragraph{Evaluation.} We select $S^*=150$ from vanilla validation only and fix it across arms. Greedy evaluation uses a $4{,}096$-token response budget on VLAA-Heldout and eight OOD benchmarks: MathVista~\citep{lu2024mathvistaevaluatingmathematicalreasoning}, MathVision~\citep{wang2024measuringmultimodalmathematicalreasoning}, MMMU-Pro~\citep{yue2025mmmuprorobustmultidisciplinemultimodal}, MMStar~\citep{chen2024rightwayevaluatinglarge}, BLINK~\citep{fu2024blink}, RealWorldQA~\citep{realworldqa2024}, VQA-RAD~\citep{lau2018dataset}, and SLAKE~\citep{liu2021slakesemanticallylabeledknowledgeenhanceddataset}. We report task performance, truncation, and 4-gram repetition; OOD means exclude low-collapse SLAKE. $\alpha = 0.5$ was fixed before the strength sweep and ranks first on validation (74.8\%). Details are in Appendix~\ref{app:implementation-details}.

\subsection{Main Results}

\paragraph{\name{} improves accuracy in and out of domain.} At $S^*$, \name{} raises in-domain accuracy from $69.3\%$ to $72.7\%$ ($+3.4$; 95\% CI $[1.6,5.4]$, $p<0.001$), driven by math ($+8.4$) and multiple choice ($+4.4$), while saturated digit accuracy falls $2.4$ points. Mean performance across seven OOD benchmarks rises from $47.5\%$ to $49.9\%$, including gains of $+6.3$ on MathVision and $+4.0$ on MMMU-Pro, while low-collapse SLAKE is nearly unchanged (Table~\ref{tab:main_result}).

\paragraph{Generic tie-breaks do not reproduce the joint gain.} Length tie-breaking improves the OOD mean to $51.4\%$ but reduces in-domain accuracy to $48.4\%$ ($-20.9$ points), especially on math. Random and repetition stay near vanilla in domain ($70.3\%$ and $68.1\%$ versus $69.3\%$) and OOD ($47.8\%$ and $47.0\%$ versus $47.5\%$). Among these matched tie-break controls, the probe score is the only signal that clearly improves both axes.

\begin{figure}[t]
    \centering
    \includegraphics[width=.5\textwidth]{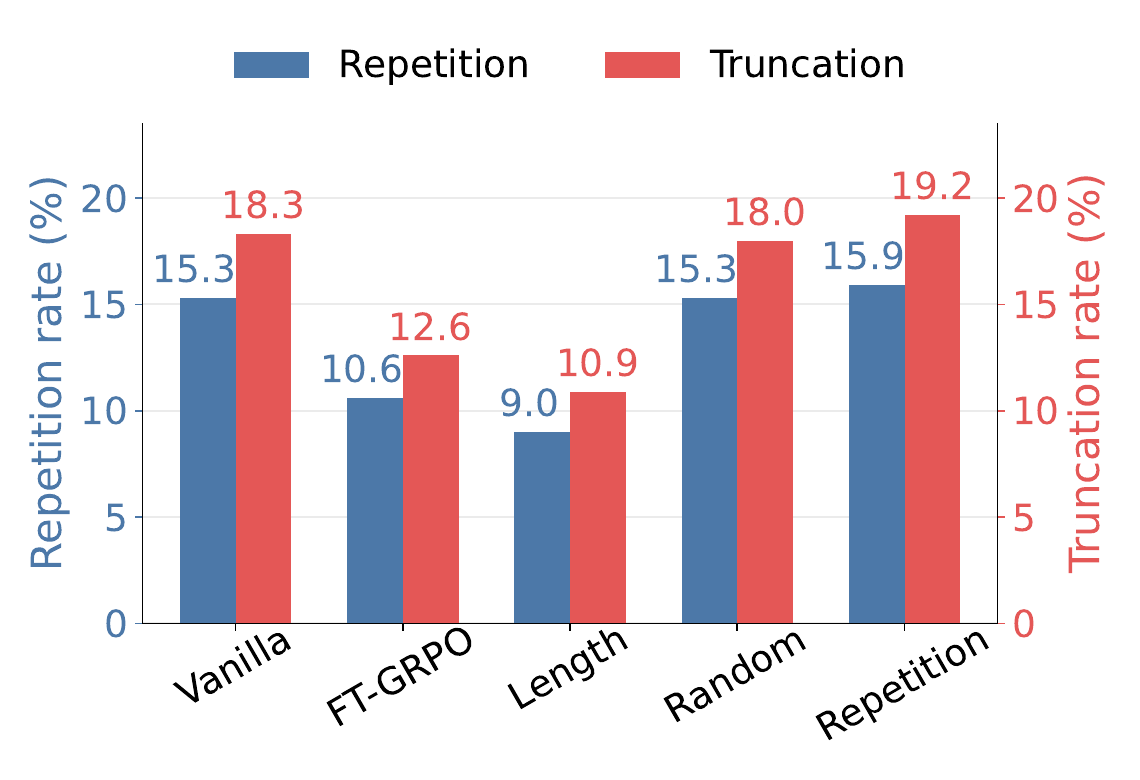}
    \caption{Mean repetition and truncation across the seven OOD collapse benchmarks at $S^*$; lower is better.}
    \label{fig:collapse-rates}
\end{figure}

\paragraph{\name{} Reduces Collapse without Sacrificing Reasoning.} Across seven OOD benchmarks, \name{} reduces 4-gram repetition from $15.3\%$ to $10.6\%$ and truncation from $18.3\%$ to $12.6\%$, roughly one third (Figure~\ref{fig:collapse-rates}). Length reaches $9.0\%$ repetition and $10.9\%$ truncation but incurs the in-domain loss above. Random leaves collapse unchanged, while repetition tie-breaking is slightly worse than vanilla ($15.9\%$ repetition; $19.2\%$ truncation).

\subsection{Ablation}

\begin{table}[t]
\centering
\scriptsize
\setlength{\tabcolsep}{3.2pt}
\begin{tabular}{lcccc}
\toprule
 & \multicolumn{1}{c}{ID} & \multicolumn{3}{c}{OOD} \\
\cmidrule(lr){2-2}\cmidrule(lr){3-5}
Method & VLAA & Math & General & Medical \\
\midrule
Vanilla GRPO & 69.3 & 34.5 & 58.6 & 53.2 \\
\midrule
\multicolumn{5}{l}{\textit{Tie-constrained: tie-break strength $\alpha$}} \\
FT-GRPO $\alpha{=}0.25$ & 70.0 & 38.6 & 59.9 & 53.6 \\
\textbf{FT-GRPO $\alpha{=}0.50$ (main)} & \textbf{72.7} & 38.5 & 59.9 & 53.5 \\
FT-GRPO $\alpha{=}0.75$ & 72.1 & 39.3 & 60.4 & 53.2 \\
FT-GRPO $\alpha{=}1.00$ & 71.4 & 39.5 & 60.0 & 53.9 \\
\midrule
\multicolumn{5}{l}{\textit{Unconstrained reward}} \\
Additive $0.7c{+}0.3f$ & 70.9 & \textbf{39.7} & \textbf{61.6} & \textbf{54.3} \\
\bottomrule
\end{tabular}
\caption{Category-average accuracy (\%), grouped as in Table~\ref{tab:main_result}. VLAA averages four held-out tasks; Math, General, and Medical average three, three, and two OOD benchmarks. Best values are bold; full results are in Appendix~\ref{app:full-ablation}.}
\label{tab:ablation_faith_additive}
\end{table}

\paragraph{Additive shaping trades in-domain accuracy for OOD gains.} The additive reward (Eq.~\ref{eq:composite-reward}) trails \name{} on VLAA-Heldout ($70.9\%$ versus $72.7\%$) but attains the highest Math, General, and Medical OOD averages ($39.7\%$, $61.6\%$, and $54.3\%$; Table~\ref{tab:ablation_faith_additive}). It also has the lowest repetition and truncation ($7.7\%$ and $10.4\%$ versus $10.6\%$ and $12.6\%$; Table~\ref{tab:ablation-collapse}). This stronger aggregate OOD/collapse-cutting performance comes without an ordering guarantee. Additive shaping can favor confident visual misreads, whereas tie constraints preserve the task-reward ordering. The additive baseline was run only at $\lambda = 0.7$  and gates its probe term by format, so this comparison is not tuning-matched. Both methods are useful, but there is an in-domain accuracy versus OOD accuracy and collapse trade-off that must be considered. Additionally, there is a trade-off regarding response-level overconfidence. A case study addresses it in Appendix \ref{app:case-study}.

\paragraph{Moderate tie-breaking gives the best trade-off.} Every tested strength improves the Math and General averages over vanilla, while Medical performance remains similar or improves (Table~\ref{tab:ablation_faith_additive}). Increasing $\alpha$ to $0.75$ lowers repetition and truncation from $10.6\%/12.6\%$ to $8.8\%/10.9\%$ but reduces VLAA accuracy to $72.1\%$; $\alpha=1.0$ adds no collapse benefit (Table~\ref{tab:ablation-collapse} in Appendix~\ref{app:full-ablation}). We therefore use $\alpha=0.5$: it is top-ranked on validation and retains gains across all three OOD groups with substantial collapse reduction.

\subsection{Probe Analysis}
 Correctness discrimination survives blanking the image (AUROC 0.770 → 0.732) but falls further under substituting a different image (0.640), so the signal depends on the image but does not verify its content. On greedy $S^*=150$ rollouts, AUROC falls from the base-policy 0.796 to 0.770 (vanilla) and 0.760 (FT-GRPO). Within-prompt pairwise ranking on sampled rollouts falls from 0.749 (base) to 0.664 [0.607, 0.718] for vanilla and 0.553 [0.494, 0.611] for FT-GRPO, whose interval includes chance; we evaluated only the base policy and $S^*$. On 2,400 rollouts per arm, FT-GRPO's image-attention share exceeds vanilla's (0.052 vs. 0.040) and remains higher in every length band (+0.0043).

\section{Related Work}

\paragraph{Attention and internal signals for RL.} Lookback Lens~\citep{chuang-etal-2024-lookback} uses attention to diagnose contextual hallucination after generation. Recent RL methods instead exploit internal signals during training: ProFIL~\citep{parekh2026dropactprobefilteredrl} probes internal activations to suppress post-commitment reasoning; Saliency-R1~\citep{gong2026saliencyr1enforcinginterpretablefaithful} rewards agreement with annotated regions; Reinforced Attention Learning~\citep{li2026reinforcedattentionlearning} directly optimizes attention; and PAPO~\citep{wang2026perceptionawarepolicyoptimizationmultimodal} rewards sensitivity to masking the image. We require no new annotations: a frozen layer--head attention probe is trained from existing verifier labels and influences learning only where the verifier is indifferent. Unlike these methods, we never optimize the policy's attention directly.

\paragraph{Reward ties in GRPO.} Rank-based methods recover signal from coarse rewards using within-group ranking reward models ~\citep{niu2026absoluterelativerethinkingreward} or rank-level advantages ~\citep{zhu2026rankgrpotrainingllmbasedconversational}. Fully tied groups are otherwise discarded by methods such as DAPO~\citep{yu2025dapoopensourcellmreinforcement} or rescued with virtual samples by AVSPO~\citep{he2026advantagecollapsegrouprelative}. \name{} instead ranks only task-reward ties with visual attention: partial-tie perturbations cannot reverse the verifier ordering, while the all-tied rescue (Eq.~\ref{eq:all-tied-rescue}) recovers an attention-probe-based learning signal.

\paragraph{Repetition collapse.} Repetitive decoding arises from self-reinforcing generation~\citep{holtzman2020degeneration,xu2022breaktheloop} and reappears as entropy collapse in RL-trained reasoners~\citep{cui2025entropy}. Length and repetition penalties~\citep{li2026tacklinglengthinflationtradeoffs,ginart2025lzpenaltyinformationtheoreticrepetition} directly suppress these symptoms but can also remove useful reasoning; entropy and optimization fixes remain content-blind~\citep{cui2025entropy,yu2025dapoopensourcellmreinforcement}. Our method instead uses a correctness-associated attention signal within correctness ties, reducing loops without directly optimizing brevity or repetition.

\section{Conclusion}

We identify layer--head visual attention as a correctness-associated signal and introduce \name{}, which uses a frozen probe only within task-reward ties. This constraint preserves correctness ordering while recovering signal from fully tied groups. Case studies show why it matters: attentive responses can still misread an image, while correct responses can emerge after low-attention loops. On Qwen3-VL-8B-Thinking, \name{} improves both in-domain and OOD performance while reducing repetition and truncation by roughly one third; generic length, random, and repetition controls do not match this trade-off. More broadly, tie-constrained advantages offer a controlled way to exploit useful but imperfect internal signals when outcome rewards are coarse.

\clearpage
\section*{Limitations}
Experiments use one model. A second training seed for vanilla GRPO and FT-GRPO reproduces the direction of the main result at about half the magnitude ($+1.9$ vs. $+3.4$ in-domain; $+1.1$ vs. $+2.1$ on the six-benchmark OOD mean); the additive baseline was not rerun, and $\lambda$ was not swept. Bootstrap intervals measure uncertainty over evaluation prompts, not over training runs.

The probe is also model-family specific (Qwen-trained probe must be retrained to transfer to a Gemma family). Probes cannot be transferred down model sizes within the same model family (8B$\to$4B) but can be transferred within type (Thinking$\to$Instruct).

FT-GRPO adds 7\% wall-clock time over vanilla GRPO. Peak memory does not increase: this reflects a change in how the generation and update phases overlap, but this was only measured over 12 steps. Reduced repetition does not by itself demonstrate improved visual faithfulness, and medical-benchmark accuracy is an offline result that does not indicate clinical suitability.

\section*{Ethics}
All datasets are used for research under their licenses: VLAA-Thinking (Apache 2.0), MathVista (CC BY-SA 4.0), MathVision (MIT), MMMU-Pro (Apache 2.0), BLINK (Apache 2.0), RealWorldQA (CC BY-ND 4.0), VQA-RAD (CC0 1.0), and SLAKE (CC BY 4.0). MMStar does not specify a license; we use it for evaluation only, as released by its authors. We use only publicly released datasets and collect no new data. We did not perform additional screening for personally identifying or offensive content beyond any performed by the dataset creators.

\bibliography{custom}

\clearpage
\appendix

\section{Case Study}
\label{app:case-study}
We score policy responses with the frozen probe and inspect what it rewards.

\subsubsection{Ex.~1} Ex. 1 is a physics MCQ question. We test Vanilla GRPO, Additive, and \name{} arms. In this response, the vanilla-GRPO-trained model misreads the graph and commits an $894$-token wrong answer.

\textbf{Prompt: What trend from graphs (c)/(d) as temperature increases?} (GT: B)\\

    Vanilla GRPO (answers D) (Faith $0.380$):
\begin{quote}\itshape
\ldots $\epsilon_1$ decreases \ldots as temperature increases, $\Gamma$ decreases.
\textbf{Wait}, but option B says \ldots the linewidth $\Gamma_1$ increases. But if
$\Gamma_1$ decreases, then B is wrong. \textbf{Wait}, maybe I misread \ldots
\textbf{Wait}, let's check the graphs again \ldots both decrease. So option D.
\end{quote}

To the probe, misreading and looping are attention signals indicative of an incorrect response. The same question answered by \name{} is shorter (229 tokens) and reads the chart correctly, then commits.

  \name{} (answers B) (Faith $0.750$):
\begin{quote}\itshape
\ldots as temperature increases, the $\epsilon_1$ data points \ldots decrease \ldots
so anisotropy $\epsilon_1$ decreases. \ldots graph (d): \ldots as temperature
increases, $\Gamma$ increases \ldots So the trend is $\epsilon_1$ decreases and
$\Gamma$ increases. That matches option B.
\end{quote}

When the Additive reward arm (Eq.~\ref{eq:composite-reward}) responds to the same question, it shows this reward structure lacks the guarantee and can rank a confident misread highly. This answer is the shortest of all, however. (105 tokens)

Additive arm (answers D) (Faith $0.753$):
\begin{quote} \emph{
    \dots graph (c) shows $\epsilon_1$ (anisotropy) vs temperature; as
    temperature increases, the data points decrease. Graph (d) shows $\Gamma_1$
    (linewidth) vs temperature; as temperature increases, the data points
    \emph{also} decrease. So both $\epsilon_1$ and $\Gamma_1$ decrease with
    temperature. That matches option D.}
\end{quote}

Placing the probe score directly in the reward teaches the additive arm to commit more concisely than FT-GRPO (229 vs 105 tokens, Faith $0.75$ vs $0.753$), but with no guarantee that this commitment respects correctness.

\section{Implementation and Metric Details}
\label{app:implementation-details}

\subsection{Preliminary Probe Experiment}
\label{app:probe-experiment}
The frozen base model generates one rollout at temperature $0.7$, five at $1.0$, and two at $1.3$ per question. The prompt-level split contains $38{,}400$ discovery and $9{,}600$ held-out responses. Labels ignore answer formatting: digit, multiple-choice, and math responses use content correctness, while localization uses $\mathrm{IoU}\geq0.5$. We fit logistic regression with $C=1$ using 474 correct and 474 incorrect responses from each task. The probe satisfies three validation checks: held-out AUROC above $0.55$, mean within-prompt score standard deviation above $0.05$, and shuffled-label AUROC below $0.55$.
Within verifier × length × repetition cells the probe still reaches 0.745 AUROC (length alone 0.633, repetition alone 0.668), so it is not a pure length or repetition heuristic.

Among the 515 held-out prompts containing both correct and incorrect responses, the probe ranks a correct response higher in $74.9\%$ of pairs. On $1{,}000$ vanilla-policy responses, its score correlates with correctness ($r=0.49$) and negatively with 4-gram repetition ($r=-0.47$), response length ($r=-0.45$), and truncation ($r=-0.28$); all correlations have $p<0.001$. These diagnostics do not make the probe a correctness oracle.

\subsection{Training}
We use the $4{,}000/400/1{,}000$ train/validation/test split of the stratified VLAA-Thinking subset and implement full-parameter GRPO with Verl on two H200 GPUs. Every variant uses seed 42 and trains for 250 steps with a batch of 16 prompts, eight responses per prompt, and a PPO mini-batch of 16. We use a learning rate of $10^{-6}$ with cosine decay and $5\%$ warmup, KL coefficient $0.04$, entropy coefficient $0.001$, and maximum prompt and response lengths of $4{,}096$ within an $8{,}192$-token envelope. The required format is \texttt{<think>\ldots</think>}\allowbreak\texttt{<answer>\ldots</answer>}. Data order, optimization, token budgets, and checkpoint cadence are shared across arms.

\subsection{Control Tie-Breakers}
\label{app:control-tiebreakers}
Each control substitutes its score for the probe output while retaining the same tie-breaking estimator. Length uses negative response-token count. Random uses seeded independent uniform scores. Repetition uses the negative maximum repeated 8-token n-gram frequency: for a response with at least 16 tokens, it divides the largest count of any token 8-gram by the number of 8-grams; shorter responses receive zero. This training signal targets verbatim loops. It is distinct from the broader 4-gram repetition evaluation metric defined below.

\subsection{Checkpoint Selection}
\label{app:checkpoint-selection}
Using only vanilla-GRPO validation, we compute a three-checkpoint moving average over the four in-domain tasks and select the first checkpoint after the last relative improvement above $1\%$. This chooses $S^*=150$, which is fixed for every arm.

\begin{figure}[t]
    \centering
    \includegraphics[width=\linewidth]{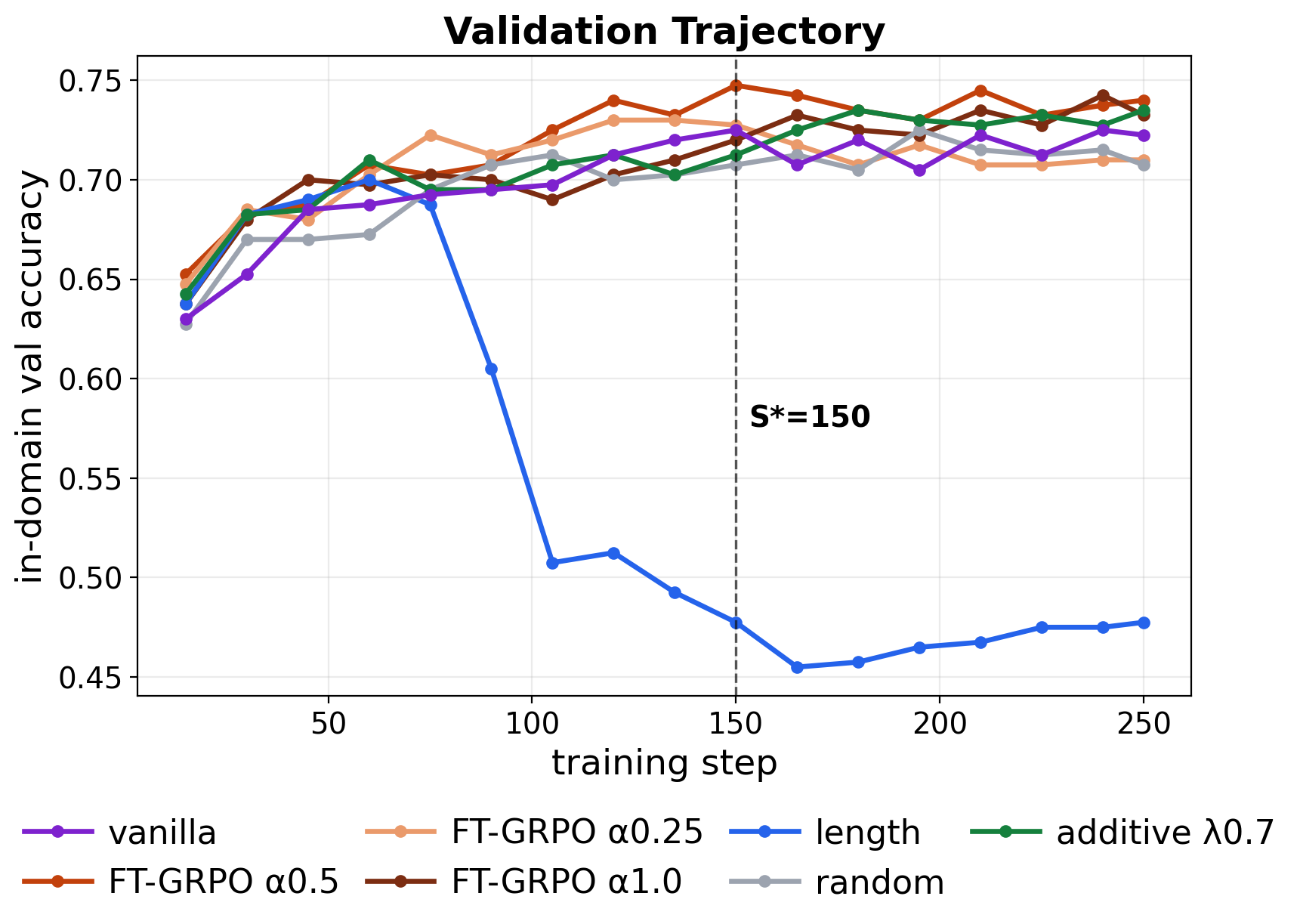}
    \caption{Validation trajectories over 250 training steps; $S^*=150$ is selected from vanilla GRPO only.}
    \label{val}
\end{figure}

\subsection{Evaluation and Answer Scoring}
We decode greedily with temperature $0$, \texttt{top\_p}=1.0, a maximum prompt length of $4{,}096$, and a maximum response length of $4{,}096$. Scoring is strict and identical across variants. We identify closed \texttt{<answer>\ldots</answer>} spans case-insensitively and score only the final closed span; a response without one receives zero credit. Digit answers use exact match, and multiple-choice answers use the first standalone option letter from A--E in the final answer span. Mathematical answers are scored by symbolic equivalence with \texttt{math\_verify}, including equivalent fractional, decimal, and boxed forms. Localization uses intersection-over-union, with $\mathrm{IoU}\geq0.5$ treated as correct when a binary decision is required. For short-answer and medical benchmarks, we use exact match for yes/no and integer targets, entity-name containment for single-token targets, and token-level F1 otherwise. The in-domain confidence interval uses paired bootstrap resampling over prompts; significance is assessed with McNemar's test.

\subsection{Collapse Metrics}
We report two response-level measures of repetition collapse. A response is counted as truncated when it does not close its reasoning block with \texttt{</think>} before reaching the generation budget. For repetition, we use 4-gram repetition~\citep{welleck2020unlikelihood}. Let $x=(x_1,\ldots,x_T)$ be the whitespace-tokenized response and $\mathcal{G}_n(x)$ the multiset of its contiguous $n$-grams. We define
\begin{equation}
\operatorname{REP}\text{-}n(x)
=1-\frac{|\operatorname{set}(\mathcal{G}_n(x))|}{|\mathcal{G}_n(x)|},
\label{eq:fourgram-repetition}
\end{equation}
and report $n=4$. The score is zero when no 4-gram repeats and approaches one as repetition increases; responses shorter than four tokens receive zero.

\section{Full Ablation Results}
\label{app:full-ablation}

\begin{table*}[t]
\centering
\scriptsize
\setlength{\tabcolsep}{2.5pt}
\resizebox{\textwidth}{!}{%
\begin{tabular}{l|ccccc|ccc|ccc|cc}
\toprule
 & \multicolumn{5}{c|}{VLAA-Heldout} & \multicolumn{3}{c|}{Math} & \multicolumn{3}{c|}{General} & \multicolumn{2}{c}{Medical} \\
\cmidrule(lr){2-6}\cmidrule(lr){7-9}\cmidrule(lr){10-12}\cmidrule(lr){13-14}
Method & Avg. & Digit & MCQ & Math & IoU & MathVista & MathVision & MMMU-Pro & MMStar & BLINK & RealWorldQA & VQA-RAD & SLAKE \\
\midrule
Vanilla GRPO & 69.3 & \textbf{96.8} & 87.2 & 58.8 & 34.4 & 33.7 & 25.4 & 44.3 & 68.5 & 52.9 & 54.4 & 53.0 & \textbf{53.4} \\
FT-GRPO $\alpha{=}0.25$ & 70.0 & 87.6 & 86.4 & 66.8 & \textbf{39.2} & 35.7 & 31.6 & \textbf{48.5} & 68.7 & 52.6 & 58.4 & 55.3 & 51.8 \\
\textbf{FT-GRPO $\alpha{=}0.50$ (main)} & \textbf{72.7} & 94.4 & \textbf{91.6} & \textbf{67.2} & 37.6 & 35.5 & 31.7 & 48.3 & 68.6 & \textbf{53.3} & 57.9 & 54.0 & 52.9 \\
FT-GRPO $\alpha{=}0.75$ & 72.1 & 96.4 & 88.8 & 65.6 & 37.6 & 36.1 & 33.9 & 48.0 & 69.1 & 52.8 & 59.3 & 53.9 & 52.5 \\
FT-GRPO $\alpha{=}1.00$ & 71.4 & 96.4 & 88.4 & 66.0 & 34.8 & \textbf{36.4} & 33.8 & 48.3 & 68.9 & 52.9 & 58.3 & 54.7 & 53.1 \\
\midrule
Additive $0.7c{+}0.3f$ & 70.9 & 94.4 & 91.2 & 63.2 & 34.8 & 35.4 & \textbf{36.1} & 47.7 & \textbf{69.7} & 53.1 & \textbf{62.1} & \textbf{56.1} & 52.5 \\
\bottomrule
\end{tabular}%
}
\caption{Per-benchmark accuracies (\%) underlying Table~\ref{tab:ablation_faith_additive}. Best values in each column are bold.}
\label{tab:ablation_faith_additive_full}
\end{table*}

\begin{table}[t]
\centering
\scriptsize
\setlength{\tabcolsep}{3pt}
\begin{tabular}{lcc}
\toprule
Method & 4-gram rep. $\downarrow$ & Trunc. $\downarrow$ \\
\midrule
Vanilla GRPO & 15.3 & 18.3 \\
FT-GRPO $\alpha{=}0.25$ & 10.5 & 12.4 \\
FT-GRPO $\alpha{=}0.50$ (main) & 10.6 & 12.6 \\
FT-GRPO $\alpha{=}0.75$ & 8.8 & 10.9 \\
FT-GRPO $\alpha{=}1.00$ & 9.3 & 11.2 \\
Additive $0.7c{+}0.3f$ & \textbf{7.7} & \textbf{10.4} \\
\bottomrule
\end{tabular}
\caption{Mean collapse rates (\%) across the seven OOD collapse benchmarks for the ablation arms.}
\label{tab:ablation-collapse}
\end{table}

\section{Probe scores over Baseline Responses}
The following responses illustrate edge cases for the probe (Ex. $2-4$) and are made by the vanilla GRPO arm.

\subsubsection{Ex.~2} A long math rollout the probe scores highly ($988$ tokens). 

\textbf{Prompt: Solve for $\cos^2 O$}.\\
GT: $\cos^2 O = \frac{2809}{4356}$ (Faith 0.835):
\begin{quote}
    \dots by the Law of Cosines, $19^2 = 11^2 + 9^2 - 2\cdot 11\cdot 9\,\cos O$,
    so $361 = 202 - 198\cos O$ and $\cos O = -\frac{159}{198} = -\frac{53}{66}$.
    \textbf{Wait}, let me verify the Law of Cosines step again to make sure I
    didn't make a mistake: $361 = 121 + 81 - 198\cos O$, so
    $361 - 202 = -198\cos O$, giving $\cos O = -\frac{53}{66}$. Correct. Then
    $\cos^2 O = \left(\frac{53}{66}\right)^2 = \frac{2809}{4356}$.
\end{quote}

The probe does not penalize this response for length because it finishes the question without repeatedly attending to its own previous text. Even when the model self-doubts, each step builds off of the last.

\subsubsection{Ex.~3} An incorrect response that was scored highly, using $349$ tokens.

\textbf{Prompt: Find the area of the parallelogram.}

GT: $C=1520$ (Faith 0.839)
\begin{quote} \emph{
    …the area of a parallelogram is base times height… the base is probably the $38$ m side, and the height is the $28$ m… area = base × height = $38 * 28.$ $38$ times $28.$  $ 30*28$ is $840$, $8*28$ is 224, so $840$+$224 = 1064$. So the area is $1064$… the answer should be A.}
\end{quote}

While the final answer was wrong in this case because the model incorrectly assumed the height of the parallelogram to be $28$m, this response works through each step with clean logic, never falling into a loop. We re-rank within ties with Faith so that within wrong responses, the policy can be encouraged towards those that commit over those that loop endlessly.

\subsubsection{Ex.~4} This MCQ response was correct (it answered D after $2{,}738$ tokens of looping) but the answer had a lower Faith score of 0.357. 

\textbf{Prompt: What trend in time over successive iterations in figures A and B?}

GT: $D =$ Time decreases. (Faith 0.357)
\begin{quote} \emph{
    …\textbf{Wait}, but the question is about the trend… \textbf{Wait}, maybe I misread… \textbf{Wait}, none of the options fit… \textbf{Wait}, maybe the question is wrong, but let's check again… }
\end{quote}
The continuous back-and-forth makes this response less preferable to other correct responses that are more concise. In practice, this response is only scored against other correct responses, and when there are none, it gets the highest reward.

\end{document}